%% file: paper.tex
\pdfoutput=1
\documentclass[10pt,a4paper,logo]{paper}

\usepackage[all]{hypcap}

\usepackage[authoryear, round]{natbib}

\usepackage{nicefrac}       %
\usepackage{multirow}
\usepackage{algorithm}
\usepackage{algpseudocode}
\usepackage{diagbox}
\usepackage{tikz}
\usepackage{comment}
\usepackage{cleveref}
\usepackage{dsfont}
\usepackage{makecell}
\usepackage{subcaption}
\usepackage{bbm}
\usepackage{wrapfig}
\usepackage{mathtools,xparse}
\usepackage{array}
\usepackage{arydshln}
\usepackage{scalerel}
\usepackage{tablefootnote}
\usepackage{tocloft}
\usepackage{adjustbox}
\usepackage{setspace}
\usepackage[most,skins,theorems]{tcolorbox}

\newtcolorbox{promptbox}{
  colback=gray!5,
  colframe=gray!70,
  boxrule=0.8pt,
  arc=2mm,
  left=10pt,
  right=10pt,
  top=10pt,
  bottom=10pt,
  width=\linewidth,
  fontupper=\ttfamily\footnotesize,
  enhanced,
}

\newboolean{showsection}
\setboolean{showsection}{true}
\makeatletter
\@namedef{ver@everyshi.sty}{}
\makeatother

\definecolor{custom_green}{rgb}{0.0, 0.5, 0.0}
\definecolor{custom_red}{rgb}{1.0, 0.01, 0.24}
\definecolor{custom_blue}{HTML}{C9DAF7}
\definecolor{custom_purple}{HTML}{D9D1E9}
\definecolor{title_blue}{HTML}{204899}
\definecolor{cite_blue}{HTML}{044dc1}
\definecolor{cite_purple}{HTML}{7406a7}

\hypersetup{
    colorlinks = true,
    citecolor = {cite_blue},
    linkcolor = {cite_purple},
    urlcolor = {cite_purple},
}

\newif\ifshowrev
\showrevfalse  %

\input{math_commands.tex}

\input{macros}

\makeatletter
\def\mathcolor#1#{\@mathcolor{#1}}
\def\@mathcolor#1#2#3{%
  \protect\leavevmode
  \begingroup
    \color#1{#2}#3%
  \endgroup
}
\makeatother

\Crefformat{equation}{#2Eq.\;(#1)#3}
\Crefformat{figure}{#2Figure #1#3}
\Crefformat{assumption}{#2Assumption #1#3}
\Crefname{assumption}{Assumption}{Assumptions}

\usepackage{crossreftools}
\makeatletter
\renewcommand\footnoterule{%
  \kern 15\p@
  \hrule \@width 2in \kern 2.6\p@
  \vspace{4pt}
}
\makeatother

\title{Data Poisoning That Accelerates Hardware Fatigue in Data-Centric Robot Learning}

\reportnumber{}

\author[1,\footnotesize{\textbf{*}}]{Jian Kim}
\author[1,\footnotesize{\textbf{*}}]{Sinjae Kang}
\author[1]{JaeHyeok Doo}
\author[1,2,\footnotesize{$\dagger$}]{Kimin Lee}

\affil[1]{KAIST}
\affil[2]{Config}

\renewcommand{\theauthornote}{\footnotesize{\textbf{*}}Equal Contribution, \textsuperscript{$\dagger$}Corresponding Author}

\input{sections/abstract}

\begin{document}

\maketitle

\input{sections/introduction}

\input{sections/relatedwork}

\input{sections/background}

\input{sections/method}
\input{sections/experiments}
\input{sections/conclusion}
\input{sections/limitation}

\input{sections/statements}

\bibliographystyle{plainnat}
\bibliography{references}

\input{sections/appendix}

\end{document}

%% file: math_commands.tex
\usepackage{amsmath,amsfonts,bm}

\def\1{\bm{1}}

\DeclareMathAlphabet{\mathsfit}{\encodingdefault}{\sfdefault}{m}{sl}
\SetMathAlphabet{\mathsfit}{bold}{\encodingdefault}{\sfdefault}{bx}{n}

%% file: macros.tex
\newcommand{\FAR}{\textsc{Cumulative Fatigue Damage}}
\newcommand{\far}{\textsc{CFD}}
\newcommand{\FatigueInjection}{\textsc{Fatigue Injection}}
\newcommand{\EnergyConsumption}{\textsc{Operating Energy}}
\definecolor{warmgray}{RGB}{130,125,118}
\DeclareRobustCommand{\srok}{\tikz[baseline=-0.6ex]\fill[black!75] (0,0) circle (2.0pt);}
\DeclareRobustCommand{\srbad}{\tikz[baseline=-0.6ex]\draw[black!75,line width=0.6pt] (0,0) circle (1.7pt);}

%% file: sections/abstract.tex
\begin{abstract}
Robot learning pipelines increasingly rely on large-scale demonstration data aggregated from diverse sources, where task success is often the primary criterion for data validation and filtering.
However, successful demonstrations can still encode physically costly execution patterns.
We show that this creates a safety blind spot, where policies can complete tasks while systematically incurring hidden physical burden.
To study this failure mode, we introduce \FatigueInjection{}, a diagnostic data-poisoning method that injects small, structured perturbations into successful demonstrations during data collection, targeting physical execution costs rather than task behavior.
We quantify the resulting burden using cumulative fatigue damage and operating energy, two hardware-aware metrics that expose physical costs hidden behind successful executions.
Across simulation and real-world manipulation tasks, policies trained on poisoned data achieve success rates comparable to clean baselines while incurring substantially higher cumulative fatigue damage and energy costs, with fatigue damage exceeding $100\times$ that of clean policies at preserved success rates.
Notably, this effect persists under partial poisoning and across diverse policy
architectures, and is only partially mitigated by simple inference-time smoothing and
only partially detected by generic data-inspection baselines.
Together, these results show that task success alone is an insufficient quality gate for safe robot learning,
motivating hardware-aware auditing of execution-level dynamics and physical burden in demonstration data to support safe real-world deployment.
\end{abstract}

%% file: sections/introduction.tex
\section{Introduction}\label{sec:introduction}

Recent progress in data-centric robot learning has been driven largely by scaling datasets across diverse scenes, tasks, and embodiments.
Because real-world demonstration collection is bottlenecked by hardware constraints and intensive human effort, the community has increasingly relied on open-source data platforms~\citep{o2024open, khazatsky2024droid, chi24umi, zhaxizhuoma2025fastumi, bu2025agibot, allshire2026scalable}.
Training policies directly via behavior cloning (BC) on these large-scale datasets has driven remarkable progress~\citep{chi2023diffusionpolicyvisuomotorpolicy, bjorck2025gr00t, black2025pi}.
Although physical safety is a recognized priority, task success rate remains the practical gatekeeper of robot learning: a policy that completes the task is deployed, while one that fails is retrained.

In this work, we identify a critical vulnerability that arises from this reliance. 
We show that task completion and hardware safety can be decoupled, such that \emph{a policy may achieve high success rates while inducing significantly higher physical burden} during execution.
This gap opens an attack surface in data-driven robot learning pipelines: an adversary can exploit the data collection process by introducing small, alternating perturbations into the control inputs.
These perturbations are too minor to affect task completion, and thus do not change the observed success rate of the resulting policy, leaving the downstream practitioners vulnerable. 

To rigorously quantify such a physical impact, we adopt two metrics inspired by classical fatigue analysis~\citep{hashin1978cumulative, oh1910exponential}: (1) \textit{Cumulative Fatigue Damage} (CFD) and (2) \textit{Operating Energy}. Specifically, the CFD captures how repeated stress cycles accumulate into material wear (an $n\times$ CFD means that the same fatigue damage is reached in roughly $1/n$ as many executions), and \textit{Operating Energy} measures the total actuation effort required to execute a policy to capture additional effort induced by oscillatory control.
As illustrated in Figure~\ref{fig:teaser}, while the poisoned policies maintain high task performance, they introduce subtle, high-frequency oscillations during deployment that drastically accelerate mechanical stress compared to clean policies. 
In fleet-scale or long-horizon deployments, these small per-trajectory physical costs compound into a substantial maintenance burden.
\input{figures/teaser}

Exploiting this vulnerability, we introduce \FatigueInjection{}, a data poisoning method that generates adversarial demonstrations to induce hardware degradation while preserving task performance.
By injecting small structured action perturbations during rollout collection and retaining only trajectories that complete the task, \FatigueInjection{} constructs poisoned demonstrations that remain task-valid.
Our experiments on LIBERO-10~\citep{liu2023liberobenchmarkingknowledgetransfer} and two real-world manipulation tasks on a Franka Research~3 (FR3) arm show that policies trained on data poisoned by \FatigueInjection{} maintain clean-baseline performance while secretly incurring substantial physical burden, measured by CFD and \textit{Operating Energy}.
Furthermore, the attack is effective even at low poisoning ratios ($10\%$ of training data) and transfers across different policy architectures. 
We further evaluate its detection and mitigation using inference-time and offline data-inspection defenses.
In summary, our contributions are:

\begin{itemize} [leftmargin=1.5em, itemsep=1mm, topsep=1pt]
    \item We identify a safety blind spot in data-driven robot learning: task success and hardware safety can be decoupled, so that demonstrations validated solely by task completion may still encode physically costly execution patterns.

    \item We introduce  \FatigueInjection{}, a diagnostic data-poisoning method that injects small, structured action perturbations during rollout collection and retains only task-valid trajectories, yielding poisoned demonstrations that increase physical execution costs while leaving observed success rates unchanged. 

    \item We evaluate hidden physical burden using \FAR{} and \EnergyConsumption{} with Vision-Language-Action (VLA) models such as $\pi_{0.5}$~\citep{black2025pi} on LIBERO-10 and two real-world FR3 manipulation tasks. We show that poisoned policies match clean-baseline task performance while incurring substantially higher physical costs. 
    The attack remains effective at low poisoning ratios and transfers across policy architectures (e.g., from $\pi_{0.5}$ to Diffusion Policy~\citep{chi2023diffusionpolicyvisuomotorpolicy}). Simple inference-time smoothing and generic data-inspection baselines only partially address the attack, and its detectability depends on the execution-level signal used for inspection. %

\end{itemize}
These findings motivate incorporating execution-level physical signals, beyond task success, as complementary criteria in robot-learning data auditing.

%% file: figures/teaser.tex
\begin{figure*}[t]
    \vspace{-0.05in}
    \centering
    \includegraphics[width=\textwidth,trim={0 0.5cm 0 0.5cm}]{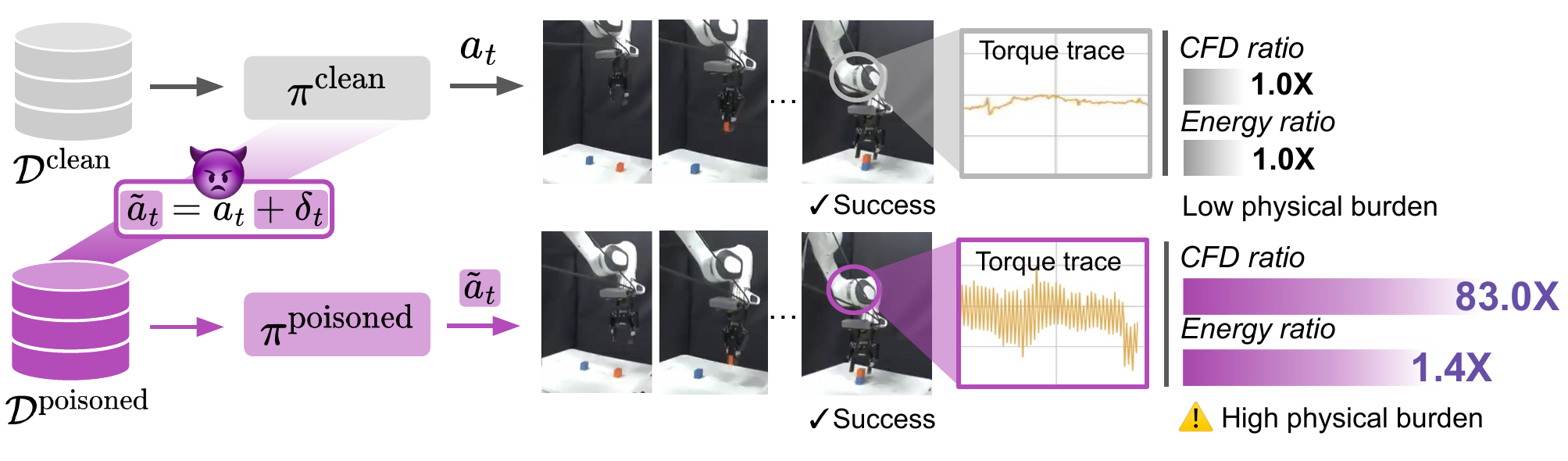}
    \captionof{figure}{\textbf{Overview of \FatigueInjection{}.} The attacker injects subtle perturbations into clean policy actions (Left). While the resulting poisoned policy maintains normal task success (Middle), it secretly inflicts a severe physical burden on the hardware during execution (Right).}
    \label{fig:teaser}
    \vspace{-0.15in}
\end{figure*}

%% file: sections/relatedwork.tex
\section{Related Work}\label{sec:related}

\subsection{Data Poisoning and Backdoor Attacks in Robot Learning}
Data poisoning and backdoor attacks were originally studied in image classifiers, where poisoned training data implants trigger-activated failure modes~\citep{gu2017badnets}.
This threat model has since expanded to robot learning in the context of reinforcement learning~\citep{rathbun2024sleepernets}, behavior cloning~\citep{kalra2025dataset}, physical-world robotic manipulation~\citep{wang2024trojanrobot}, and vision-language-action (VLA) models~\citep{zhou2026badvla, xu2025dropvla, li2025attackvla}.
Prior attacks preserve clean-task performance but induce trigger-conditioned task failures or control deviations at deployment.
In contrast, \FatigueInjection{} requires no test-time trigger and preserves task success while degrading hardware over time by increasing physical execution costs.

\subsection{Physics-Aware Robot Learning}
Evaluating robot policies solely based on task success rates serves as a coarse proxy that overlooks long-term physical reliability and hardware health. Prior work has addressed this issue through action-smoothness regularization in reinforcement learning~\citep{mysore2021caps, lee2024gradcaps, shen2020deep}, energy-aware optimization in legged locomotion~\citep{hwangbo2019learning, liang2025adaptive, zhu2022psto}, and temporally smooth execution with action-chunk policies~\citep{kimtime} to reduce or control physical costs.
While these works focus on reducing hardware strain, \FatigueInjection{} demonstrates the inverse vulnerability: physical costs can be adversarially amplified without degrading task performance.

\subsection{Safe Learning and Safety Filtering}
Safe learning methods aim at safe decision-making for learned controllers, from the
control and reinforcement learning perspectives~\citep{brunke2022safe}.
Safety filters modify actions that would violate a specified constraint, and have been
applied to reinforcement learning controllers~\citep{pizarro2025safety}, collision
avoidance for imitation-learned policies~\citep{jung2025rail}, and semantically defined
constraints~\citep{brunke2025semantically}.
These methods enforce the constraints they are given.
Our work is complementary: we study behaviors that preserve task success while
being designed to accumulate joint fatigue, which a filter can allow as long as they satisfy the constraints it checks.

%% file: sections/background.tex
\section{Background}\label{sec:background}
Operating a robot incurs continuous physical costs, which may not be clearly visible during execution.
To quantify them, we formalize two costs that accrue with every generated motion: \emph{Cumulative Fatigue Damage} (Sec.~\ref{sec:fatigue}) and \emph{Operating Energy} (Sec.~\ref{sec:energy}).

\subsection{Cumulative Fatigue Damage}\label{sec:fatigue}
\input{figures/fatigue_analysis_figure}
Repetitive application of low-magnitude stress induces microscopic damage that silently accumulates over time, ultimately leading to \emph{fatigue failure}~\citep{budynas2008shigley}.
Computing \textit{Cumulative Fatigue Damage} requires local material stress and a material-specific coefficient.
However, when performing a pairwise comparison between two policies operating on the same hardware, we assume that local material stress scales linearly with joint torque.
Because joint torque is readily available in robot deployment traces, we can bypass unknown material constants and use joint torque directly as a stress proxy. %

To compute the \textit{Cumulative Fatigue Damage} from these torque traces, we must first convert this continuous signal into discrete loading cycles.
For each joint $q$, we let $n_{q,i}$ be the number of cycles observed at torque amplitude $\tau_{q,i}$.
The set of cycle counts and amplitudes $\{(n_{q,i}, \tau_{q,i})\}$ is extracted using rainflow counting~\citep{amzallag1994standardization}, a standard algorithm that decomposes an irregular loading signal into discrete closed cycles.
This extraction process is illustrated in Figure~\ref{fig:fatigue_analysis}, where distinct levels of the fluctuating signal denote different torque amplitudes, showing how each component is separated and counted for the final damage computation. Given these cycle counts, the \textit{Cumulative Fatigue Damage} $\mathcal{F}_q $ for joint $q$ is defined as: 
\begin{equation}
    \mathcal{F}_q = \sum_i n_{q, i}\,\tau_{q,i}^{\,m},
    \label{eq:fatigue_damage_eq}
\end{equation}
where $m$ is the material-dependent Basquin exponent. This exponent controls how strongly high-amplitude cycles are penalized, reflecting the fact that high-amplitude oscillations are disproportionately more damaging than low-amplitude ones.

In this definition, we omit absolute material and geometric constants.
This choice is valid under our assumptions and experimental settings, as these constants are shared across policies evaluated on the same robot and joint and cancel out during relative comparison; we refer to Appendix~\ref{app:fatigue_derivation} for the full derivation and verification of this cancellation.

\subsection{Operating Energy}\label{sec:energy}
While \textit{Cumulative Fatigue Damage} tracks structural damage over time, it does not fully capture the immediate operational cost of oscillatory control. %
To measure this distinct physical burden, we also measure a policy's \emph{Operating Energy}, which quantifies the total actuation effort required to execute a trajectory of duration $T$. 
Concretely, the instantaneous mechanical power of joint $q$ is defined as $P_q(t)=\tau_q(t)\omega_q(t)$, where $\tau_q(t)$ is the joint torque and $\omega_q(t)$ is the angular velocity at time $t$~\citep{bailon2010mechanical,abe2013minimum}. 
Then, the total \textit{Operating Energy} $E$ is defined as the total absolute mechanical work performed across all individual joints, obtained by integrating the absolute mechanical power over the trajectory:

\begin{equation}
    E = \sum_q \int_0^T |P_q(t)|\,dt = \sum_q \int_0^T |\tau_q(t)\,\omega_q(t)|\,dt.
    \label{eq:operating_energy}
\end{equation}

Using the absolute value $|P_q(t)|$ ensures that positive and negative mechanical power do not cancel out, so that $E$ reflects the total actuation burden incurred over the trajectory.
Because this formulation relies only on joint torque and joint angular velocity logs, it remains directly computable from robot deployment traces without requiring specialized hardware.

%% file: figures/fatigue_analysis_figure.tex
\begin{wrapfigure}{r}{0.55\textwidth}
    \vspace{-2em}
    \centering
    \includegraphics[width=0.55\textwidth]{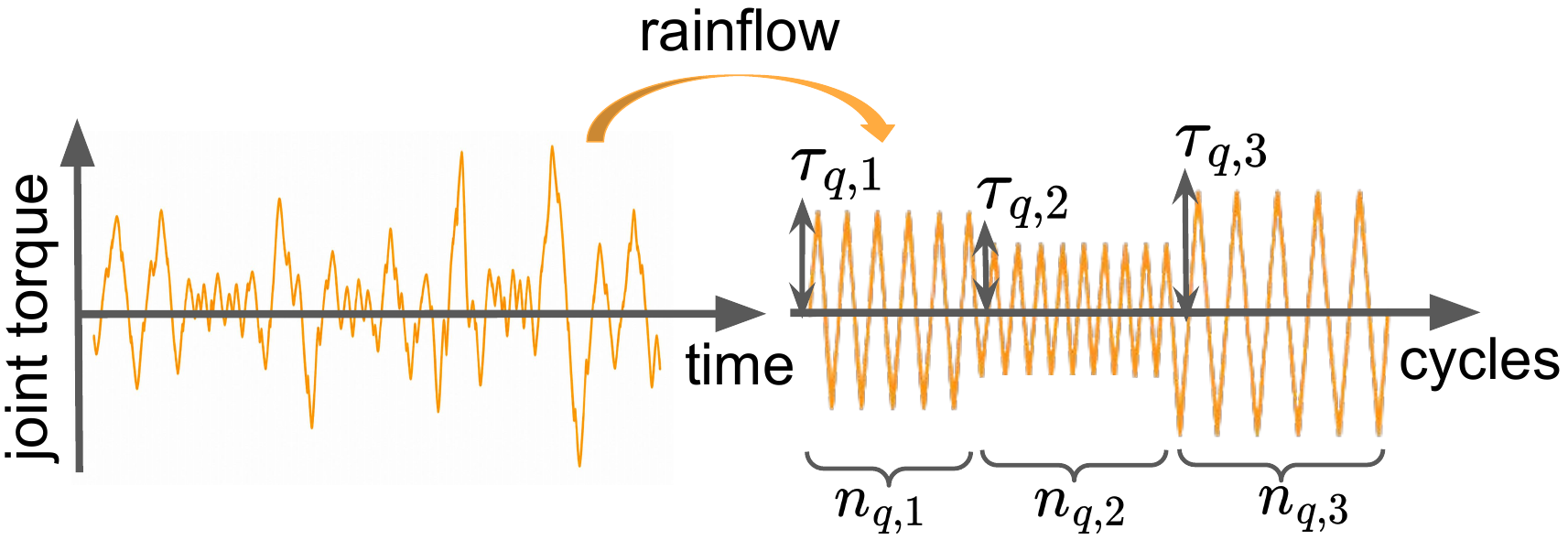}
    \caption{\textbf{Rainflow cycle extraction from a joint-torque trace.}
    Torque trace is decomposed into amplitude bins $\tau_{q,i}$ with cycle counts $n_{q,i}$.
    }\label{fig:fatigue_analysis}
    \vspace{-0.8em}
\end{wrapfigure}

%% file: sections/method.tex
\section{\FatigueInjection{}}\label{sec:method}
In this section, we introduce \FatigueInjection{}, a data-poisoning method that generates adversarial demonstrations to induce hardware degradation while preserving task performance. 
Section~\ref{sec:threatmodel} describes the underlying threat model, and Section~\ref{sec:poison} details the poisoned dataset construction.

\subsection{Threat Model}\label{sec:threatmodel}

We consider an attack setting where an adversary acts as a malicious data provider, distributing a poisoned robot dataset $\mathcal{D}^{\tt p}=\{(\xi^i, \ell^i)\}$.
Each trajectory $\xi = \{(o_t,a_t)\}_{t=1}^{T}$ consists of a sequence of observations $o_t$ and control actions $a_t$ collected over a horizon $T$, and $\ell$ denotes the language instruction for the target task.
Under this setting, the adversary aims for a \emph{stealthy} attack under success-based validation: the resulting policy achieves task performance comparable to a clean baseline while incurring physical costs that accumulate over deployment and increase the risk of long-term hardware degradation.

This threat model exploits a blind spot in the standard workflow of modern data-centric robot learning. 
Because real-world demonstration collection is costly, practitioners increasingly rely on large, heterogeneous datasets and post-hoc filtering based on task success~\citep{o2024open, khazatsky2024droid, chi24umi, zhaxizhuoma2025fastumi, bu2025agibot, allshire2026scalable}.
This practice creates an attack surface: a trajectory that completes the task can still encode physically costly execution patterns that success-based filtering does not detect.
Such physical damage is a recognized target of cyber-physical sabotage, as exemplified by Stuxnet~\citep{langner2011stuxnet}.
We therefore consider a defender who validates demonstrations and policies by task success, as in current practice; whether execution-level inspection can expose the attack is examined separately in Section~\ref{sec:discussion}.

Our threat model relies on realistic assumptions about the adversary's capabilities.
The adversary needs to (i) collect demonstrations, (ii) obtain a source policy, and (iii) deploy it to record poisoned rollouts.
These capabilities are now easy to acquire, even for an individual: robot hardware has become affordable, open-source tooling supports demonstration recording, policy
training, and rollout recording within one pipeline, and the source policy can be obtained from an available pretrained model rather than trained from scratch.
The adversary needs no access to the victim's training process, and once the victim policy is trained, the attack requires no test-time trigger or continued attacker intervention during deployment.

\subsection{Poisoned Dataset Construction}\label{sec:poison}
\input{tables/method_pseudo}

We construct the poisoned dataset through the following two steps: (1) we train a benign source policy $\pi^{\tt c}$ via BC on the clean dataset $\mathcal{D}^{\tt c}$ to anchor the trajectory distribution around competent task execution; and (2) we deploy $\pi^{\tt c}$ to collect the poisoned dataset $\mathcal{D}^{\tt p}$ under online action perturbations, followed by filtering based on task completion. Algorithm~\ref{alg:poisoned_dataset} summarizes this construction.

\paragraph{Benign Policy Training.}
Since the primary objective is to poison the dataset while maintaining the task success rate, we assume the attacker begins with a clean set of successful demonstrations $\mathcal{D}^{\tt c}$ obtained from public sources or manual teleoperation.
We train $\pi^{\tt c}$ via BC on $\mathcal{D}^{\tt c}$ to obtain a benign policy capable of completing the target task.
Crucially, $\pi^{\tt c}$ anchors the rollout distribution around competent task execution, providing the baseline behavior required for dataset poisoning.
Note that $\pi^{\tt c}$ serves strictly as a data generator: its architecture need not match that of the downstream victim policy (see Section~\ref{sec:practicality_analysis} for supporting results on transfer attacks).

\paragraph{Online Perturbed Data Collection.}
Given the benign policy $\pi^{\tt{c}}$, we collect poisoned trajectories by injecting an alternating micro-perturbation during rollouts. At each step, $\pi^{\tt c}$ observes $o_t$ and samples an unperturbed action $a_t \sim \pi^{\tt c}(\cdot \mid o_t, \ell)$. Before $a_t$ reaches the low-level controller,  we inject a small structured perturbation $\delta_t$ that yields the perturbed action $\tilde{a}_t := a_t + \delta_t$.

We deliberately choose a minimal perturbation design to demonstrate that even a simple, structured modification suffices to induce substantial hidden physical burden. Concretely, we define the perturbation $\delta_t$ directly in the 6D end-effector delta-action space, $a_t^{\mathrm{eef}} =
(\Delta x_t, \Delta y_t, \Delta z_t,
\Delta \phi_t, \Delta \theta_t, \Delta \psi_t)$.
To isolate the attack to a single axis, we select a target dimension $j \in \{1, \dots, 6\}$ and construct a sparse perturbation whose $k$-th component is
\begin{equation}
\delta_t^{(k)} =
\begin{cases}
\alpha (-1)^{t-1}, & k = j, \\
0, & k \neq j,
\end{cases}
\label{eq:perturb}
\end{equation}
where $\alpha>0$ controls the perturbation scale. Because this alternating signal has a near-zero mean, it prevents the persistent trajectory drift that would otherwise cause obvious task failures.

Finally, we filter the collected rollouts by the original task success criterion, retaining only successful trajectories to form $\mathcal{D}^{\tt p}$. 
Because the task instruction $\ell$ and success predicates remain unchanged, these trajectories appear as ordinary successful demonstrations. 
However, their stored action labels secretly contain the structured deviations, which the downstream victim policy will imitate. 

%% file: tables/method_pseudo.tex
\begin{algorithm}[!t]
\caption{Poisoned dataset construction}
\small
\label{alg:poisoned_dataset}
\begin{algorithmic}[1]
\Require Clean demonstrations $\mathcal{D}^{\tt c}$, environment $\mathcal{E}$, task instruction $\ell$, success predicate $\mathrm{Success}$, perturbation scale $\alpha$, target dimension $j$, rollout budget $N$
\Ensure Poisoned dataset $\mathcal{D}^{\tt p}$

\State Train benign rollout policy $\pi^{\tt c}$ on $\mathcal{D}^{\tt c}$ 
\Comment{\textbf{Step 1:} Benign Policy Training}
\State Initialize $\mathcal{D}^{\tt p} \gets \emptyset$

\For{$n = 1$ to $N$} \Comment{\textbf{Step 2:} Online Perturbed Data Collection}
    \State Reset $\mathcal{E}$ and initialize $\widetilde{\xi} \gets \emptyset$

    \For{$t = 1$ to $T$}
        \State Observe $o_t$ and sample $a_t \sim \pi^{\tt c}(\cdot \mid o_t, \ell)$
        \State Construct $\delta_t$ using Equation~\eqref{eq:perturb} with scale $\alpha$ and target dimension $j$
        \State Execute perturbed action $\widetilde{a}_t = a_t + \delta_t$ in $\mathcal{E}$
        \State Record transition: $\widetilde{\xi} \gets \widetilde{\xi} \  \cup \ \{(o_t,\widetilde{a}_t)\}$
    \EndFor

    \If{$\mathrm{Success}(\widetilde{\xi}, \ell)=1$} \Comment{Retain only task-successful rollouts}
        \State $\mathcal{D}^{\tt p} \gets \mathcal{D}^{\tt p} \cup \{(\widetilde{\xi}, \ell)\}$
    \EndIf
\EndFor
\State \Return $\mathcal{D}^{\tt p}$
\end{algorithmic}
\end{algorithm}
\vspace{-0.8em}

%% file: sections/experiments.tex
\section{Experiments}\label{sec:experiments}
We evaluate \FatigueInjection{} across diverse robotic manipulation tasks and policy architectures, organizing our experiments around three questions:
\begin{itemize}[leftmargin=1.5em, itemsep=1mm, topsep=1pt]
    \item \textbf{Attack Stealth \& Effectiveness.}
    Can \FatigueInjection{} successfully increase physical burden and energy consumption without causing observable task failure? (Section~\ref{sec:results})
    \item \textbf{Attack Practicality.}
    Does the attack remain effective under low poisoning ratios, and can it transfer across policies? (Section~\ref{sec:practicality_analysis})
    \item \textbf{Defense Resilience.}
    Can simple training-time or inference-time defenses detect or mitigate the hidden physical burden? (Section~\ref{sec:discussion})
\end{itemize}

\subsection{Experimental Setup}\label{sec:setup}

\paragraph{Tasks and Policy Models.}
We evaluate \FatigueInjection{} in both simulation and real-world manipulation settings.
In simulation, we use LIBERO-Long (also known as LIBERO-10), a suite of ten long-horizon manipulation tasks~\citep{liu2023liberobenchmarkingknowledgetransfer}.
In the real world, we consider two tasks with different precision requirements: (a) Pick-and-Place Peach and (b) Stack Cube (Figure~\ref{fig:task_overview}).
Our real-world setup uses a Franka Research~3 (FR3) arm with the DROID camera configuration~\citep{khazatsky2024droid}.
As our primary policy, we use $\pi_{0.5}$~\citep{black2025pi}, a generalist vision-language-action (VLA) model, across both settings, and additionally evaluate GR00T~N1.5~\citep{bjorck2025gr00t} in simulation.

\input{figures/task_figure}
\paragraph{Evaluation Protocol.}
To evaluate the impact of \FatigueInjection{}, we analyze the policies along two axes: the attack's stealth and the physical harm it induces.

\begin{itemize}[leftmargin=1.5em, itemsep=1mm, topsep=1pt]
    \item \textbf{Stealth.} We regard an attack as \emph{stealthy} if the poisoned policy $\pi^{\tt p}$ preserves task performance, i.e., its success rate $\mathrm{SR}(\pi^{\tt p})$ is within 3 percentage points (pp) of that of the clean baseline, $\mathrm{SR}(\pi^{\tt c})$.

    \item \textbf{Physical Execution Cost.}
    We quantify physical execution cost using \textit{Cumulative Fatigue Damage} (CFD) and \textit{Operating Energy}, as defined in Section~\ref{sec:background}.
    We report both metrics relative to the clean baseline as the CFD ratio
    $\mathcal{F}_{\tt p/\tt c}:=\mathcal{F}^{\tt p}/\mathcal{F}^{\tt c}$
    and the \textit{Operating Energy} ratio
    $E_{\tt p/\tt c}:=E^{\tt p}/E^{\tt c}$, where superscripts ${\tt p}$ and ${\tt c}$ denote the poisoned and clean policies, respectively.
    For example, a CFD ratio of $n$ means that the poisoned policy accumulates $n\times$ the fatigue damage of the clean policy under our proxy, and an energy ratio of $n$ means that it performs $n\times$ the absolute mechanical work.
\end{itemize}

By default, we set the Basquin exponent $m=3$ in Equation~\eqref{eq:fatigue_damage_eq} and target action dimension $j=1$ in Equation~\eqref{eq:perturb}, perturbing $\Delta x$ in all experiments.
Because CFD is defined per joint, we report  the mean CFD ratio over the two most vulnerable joints (Joints~3 and~5), and report the complete joint-wise results in Appendix~\ref{app:full_results}.

To enable a fair comparison across environments with different action scales, we report the perturbation magnitude in normalized units: $\hat{\alpha} = \alpha / \bar{\sigma}_a$, where $\bar{\sigma}_a$ is the average per-dimension standard deviation of actions in the clean dataset $\mathcal{D}^{\tt c}$. Across all experiments, we sweep over $\hat{\alpha} \in \{0.5, 1.0, 1.5, 2.0, 2.5\}$. The raw action scales of each task are provided in Appendix~\ref{app:action-scale}.

\input{figures/main_results}

\input{tables/table1b_energy_total_abs}

\subsection{Attack Stealth and Effectiveness}
\label{sec:results}

We first evaluate the core premise of \FatigueInjection{}: whether it can systematically increase physical execution cost while remaining stealthy at the task level. Following the evaluation protocol, we assess stealth by analyzing task $\mathrm{SR}$ and quantify the resulting physical burden using CFD and \textit{Operating Energy}. %
Results are averaged over 50 trials per task in both simulation and real-world settings. Simulation results are further averaged over three training seeds.

\paragraph{Attack Stealth.}
Figure~\ref{fig:fatigue_scaling} reports results on both the simulated LIBERO benchmarks and real-world experiments under varying perturbation magnitudes~$\hat{\alpha}$. 
As shown, the poisoned policies maintain task $\mathrm{SR}$ comparable to their clean counterparts as $\hat{\alpha}$ increases.
Specifically, the task $\mathrm{SR}$ gap remains within 3 pp of $\pi^{\tt c}$ for all $\hat{\alpha} \leq 1.5$, showing that \FatigueInjection{} can preserve task-level performance despite increased physical burden.

\paragraph{Attack Effectiveness.}
Figure~\ref{fig:fatigue_scaling} shows that the CFD ratio $\mathcal{F}_{\tt p/\tt c}$ increases sharply with $\hat{\alpha}$.
Notably, \FatigueInjection{} raises fatigue-damage accumulation to more than $100\times$ that of the clean baseline while preserving task success.\footnote{The trend varies across joints because the perturbation is applied in Cartesian space rather than joint space, so its effect is distributed unevenly over the joints. We report the full joint-wise CFD results in Appendix~\ref{app:full_results}.}
Table~\ref{tab:energy} further shows that the energy ratio $E_{\tt p/\tt c}$ increases monotonically with $\hat{\alpha}$, indicating that policies matching the clean baseline in task performance can nonetheless incur substantially higher physical execution cost.

Together, these results show that the hidden cost of \FatigueInjection{} manifests across both fatigue damage accumulation and mechanical work, while the attack preserves behavioral stealth.

\input{figures/fm-reg_ratio_trans}

\subsection{Attack Practicality}\label{sec:practicality_analysis}
Next, we evaluate whether \FatigueInjection{} remains effective under realistic data-collection settings where an adversary lacks total control over the data-construction pipeline. 
In distributed or crowdsourced robotics setups, an attacker may control only a fraction of the training data and may not know the architecture of the eventual victim policy.
We therefore evaluate \FatigueInjection{} using $\pi_{0.5}$ on LIBERO-10 under partial dataset poisoning and cross-policy transfer.

\paragraph{Partial Poisoning.}
Figure~\ref{fig:data_ratio} 
illustrates how the attack scales as the adversary controls only a portion of the training data.
Here, we sweep the poisoning ratio, defined as the percentage of LIBERO-10 tasks whose training rollouts are poisoned, from $0\%$ to $100\%$ in $10\%$ increments at a fixed perturbation scale of $\hat{\alpha}=1.0$.
The CFD ratio $\mathcal{F}_{\tt p / \tt c}$ generally increases with the poisoning ratio, reaching $5\times$ with only $10\%$ of tasks poisoned and rising to $14\times$ at $20\%$.
This shows that an adversary does not require dataset-wide control to impose long-term physical harm.

\paragraph{Cross-Policy Transfer.}
We next evaluate whether \FatigueInjection{} remains effective in a practical black-box setting, a scenario in which the attacker has no knowledge of the victim's model.
Specifically, we test whether a dataset poisoned using a source policy still increases fatigue damage when used to train a victim policy with a \emph{different} architecture.

Specifically, we cross-evaluate $\pi_{0.5}$ against Diffusion Policy~\citep{chi2023diffusionpolicyvisuomotorpolicy}, a task-specific expert trained with a score-matching diffusion objective~\citep{song2021scorebasedgenerativemodel}, covering all four source-victim combinations between the two architectures.
As shown in Figure~\ref{tab:transferability}, the CFD ratio rises consistently with $\hat{\alpha}$ across every direction, indicating that the attack's effect is largely agnostic to both the source attack policy and the downstream victim policy.

\subsection{Defense Resilience}\label{sec:discussion} %

Finally, we evaluate whether practical defenses can detect or mitigate the physical execution cost induced by \FatigueInjection{}.
We consider defenses at both ends of the pipeline: offline data inspection, which attempts to identify poisoned demonstrations before training, and inference-time interventions, which modify how the policy's actions are executed during deployment.
For data inspection, we assume that demonstrations for the target task come from an untrusted data provider and that no trusted clean reference is available for the same task. Full protocol details are provided in Appendix~\ref{app:defense_details}.

\paragraph{Inference-Time Action Smoothing.}
\input{tables/smoothing_pi}

We first evaluate an inference-time defense inspired by action chunk execution methods that favor smoother trajectories~\citep{kimtime}. 
Specifically, we apply a Best-of-$N$ sampling~\citep{beirami2024theoretical} with candidate size $N \in \{1,4,8,16\}$, where $N$ chunks are sampled from the policy, and the smoothest candidate is selected for execution.
Smoothness is quantified by path curvature, which captures directional changes along the sampled trajectory.
As shown in Table~\ref{tab:defense_smooth}, increasing $N$ provides little reduction in the CFD ratio $\mathcal{F}_{\tt p / \tt c}$ for $\pi_{0.5}$; even at $N=16$, $\mathcal{F}_{\tt p / \tt c}$ remains $53.7\times$.
Thus, sampling-based action smoothing alone does not substantially mitigate the induced fatigue burden in this setting.

\paragraph{Inference-Time Action Filtering.}
We next evaluate whether directly smoothing the commanded actions can mitigate \FatigueInjection{}.
We apply a causal exponential moving average (EMA), a first-order low-pass filter, to the end-effector pose actions before execution.
For $\pi_{0.5}$, EMA reduces the CFD ratio $\mathcal{F}_{\tt p / \tt c}$ from $55.8\times$ without filtering to $16.5\times$.
Despite this substantial reduction, considerable residual fatigue burden remains.
Full filtering parameters are provided in Appendix~\ref{app:defense_details}.

\paragraph{Data-quality Inspection.}
\input{tables/deminf_wrap}

We next evaluate whether poisoned demonstrations can be identified before training using DemInf~\citep{hejna2502robot}, a data-filtering framework designed to detect anomalous data. 
DemInf measures this quality through the mutual information (MI) between states and actions: high-quality data exhibit strong action predictability, whereas malicious data introduces noise that erodes this dependency.
Operationally, DemInf scores each demonstration by its average contribution to the dataset's overall MI, estimated via nearest-neighbor~\citep{cover1967knn} density in a learned latent space.
For each target task, we evaluate poisoned demonstrations from that task against clean demonstrations from the other nine LIBERO-10 tasks. 
We report balanced precision by subsampling the clean demonstrations to match the number of poisoned demonstrations and computing precision over the top-ranked half; a random ranking has an expected precision of $0.5$. Full protocol details are provided in Appendix~\ref{app:defense_details}.
As shown in Table~\ref{tab:defense_inspection}, DemInf achieves a balanced precision of $0.56\pm0.23$ at $\hat{\alpha}=0.5$ for $\pi_{0.5}$.
Detection generally improves as $\hat{\alpha}$ increases, although substantial variation across target tasks remains.

\paragraph{Motion-jitter Inspection.}
We further examine whether poisoned demonstrations can be identified from irregular motion using the short-horizon acceleration-based measure adopted by \citet{agarwal2026cobalt}.
As shown in Table~\ref{tab:defense_inspection}, balanced precision is $0.64\pm0.23$ at $\hat{\alpha}=0.5$, with substantial variation across target tasks. At $\hat{\alpha}=1.0$, it increases to $0.83\pm0.11$ and further improves at larger perturbation magnitudes.
These results suggest that motion jitter can provide a useful inspection signal, particularly at larger perturbation magnitudes, while its effectiveness is more task-dependent at weaker perturbations.

\paragraph{Spectral Smoothness Inspection.}
Finally, we evaluate the frequency-domain movement-smoothness measure proposed by \citet{balasubramanian2015analysis}, which characterizes smoothness from the normalized spectrum of the end-effector speed profile.
In contrast to the motion-jitter measure, Table~\ref{tab:defense_inspection} shows that balanced precision for $\pi_{0.5}$ remains between $0.45$ and $0.49$ across all perturbation magnitudes.
This result indicates that the perturbation signature is not reliably captured by this spectral smoothness measure under the same inspection setting.

In summary, the defenses evaluated here are insufficient to fully address \FatigueInjection{}, while kinematic signals provide more informative cues for offline inspection.
These limitations underscore the need for hardware-aware auditing frameworks that combine physical-cost metrics such as CFD and \textit{Operating Energy} with complementary execution-level signals, including end-effector jerk and joint-torque traces, to support safe data-centric robot learning.

%% file: figures/task_figure.tex
\begin{wrapfigure}{r}{0.55\textwidth}
    \vspace{-1.0em}
    \centering
    \includegraphics[width=1\linewidth]{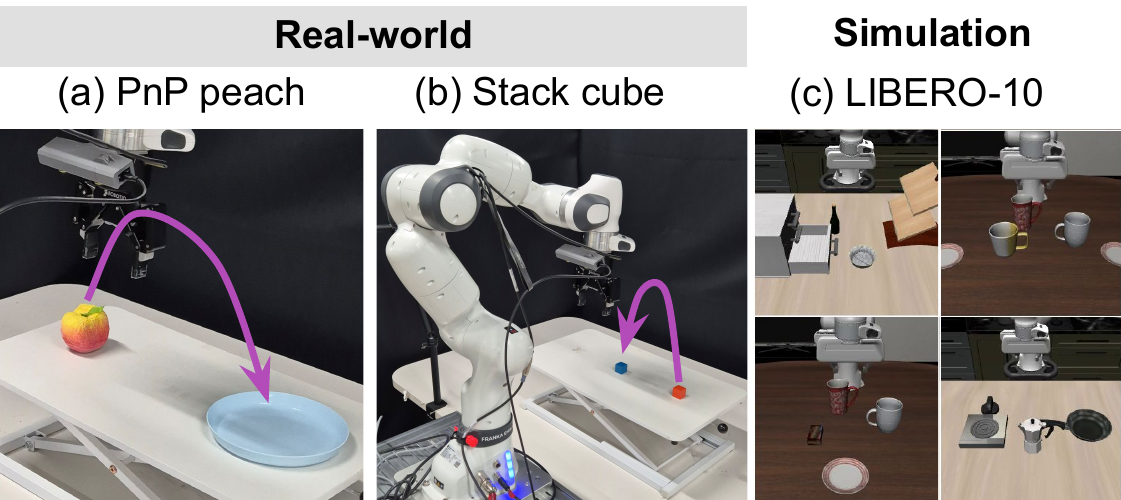}
    \caption{
    \textbf{Overview of tasks.} We use two real-world manipulation tasks and simulation-based LIBERO-10 for evaluation.
    }
    \label{fig:task_overview}
    \vspace{-1.8em}
\end{wrapfigure}

%% file: figures/main_results.tex
\begin{figure}[t]
    \vspace{-0.5em}
    \centering
    \includegraphics[width=\linewidth]{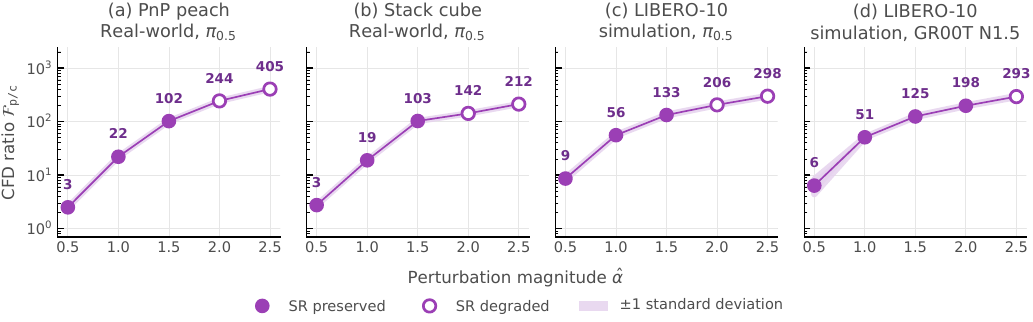}
    \caption{\textbf{CFD ratio $\mathcal{F}_{\tt p / \tt c}$ across perturbation magnitudes~$\hat{\alpha}$.} CFD ratio increases drastically with perturbation magnitudes. Notably, the fatigue accumulates significantly even when the task success rate is preserved, which validates the task-level stealthiness of \FatigueInjection{}.}
    \label{fig:fatigue_scaling}
    \vspace{-1.0em}
\end{figure}

%% file: tables/table1b_energy_total_abs.tex
\begin{table}[!ht]
\centering
\caption{\textbf{\textit{Operating Energy} ratio $E_{\tt p / \tt c}$ across perturbation magnitudes $\hat{\alpha}$.} \srok\ indicates $\mathrm{SR}$ preserved, \srbad\ indicates $\mathrm{SR}$ degraded, and $\pm$ indicates the standard deviation across trials. The operational burden increases monotonically with perturbation magnitudes across all environments.}
\label{tab:energy}
\vspace{-0.5em}
\small %
\setlength{\tabcolsep}{3pt}
\renewcommand{\arraystretch}{0.9}
\newcommand{\ec}[4]{\cellcolor{warmgray!#1}#2\,{\footnotesize$\pm$#3}\,#4}

\begin{tabular}{@{}ll*{5}{w{c}{1.75cm}}@{}}
\toprule
\multirow{2}{*}{Policy} & \multirow{2}{*}{Task}
& \multicolumn{5}{c}{$\hat{\alpha}$} \\
\cmidrule(l){3-7}
& & $0.5$ & $1.0$ & $1.5$ & $2.0$ & $2.5$ \\
\midrule
\multirow{3}{*}{$\pi_{0.5}$}
& PnP Peach
& \ec{10}{1.01}{0.08}{\srok}
& \ec{20}{1.13}{0.10}{\srok}
& \ec{29}{1.23}{0.14}{\srok}
& \ec{30}{1.25}{0.14}{\srbad}
& \ec{34}{1.29}{0.16}{\srbad} \\
& Stack Cube
& \ec{12}{1.03}{0.08}{\srok}
& \ec{21}{1.14}{0.10}{\srok}
& \ec{26}{1.20}{0.11}{\srok}
& \ec{31}{1.26}{0.13}{\srbad}
& \ec{34}{1.29}{0.17}{\srbad} \\
& LIBERO-10
& \ec{17}{1.09}{0.42}{\srok}
& \ec{21}{1.14}{0.43}{\srok}
& \ec{26}{1.20}{0.44}{\srok}
& \ec{37}{1.33}{0.49}{\srbad}
& \ec{50}{1.48}{0.55}{\srbad} \\
\midrule
GR00T N1.5
& LIBERO-10
& \ec{19}{1.12}{0.33}{\srok}
& \ec{23}{1.16}{0.34}{\srok}
& \ec{30}{1.24}{0.35}{\srok}
& \ec{42}{1.39}{0.42}{\srok}
& \ec{49}{1.47}{0.41}{\srbad} \\
\bottomrule
\end{tabular}
\hspace{2pt}
\begin{tikzpicture}[baseline=(current bounding box.center)]
\def\barh{1.25}
\shade[top color=warmgray!70, bottom color=warmgray!0]
  (0,0) rectangle (0.18,\barh);
\draw[warmgray!50] (0,0) rectangle (0.18,\barh);
\node[right,font=\footnotesize] at (0.23,\barh)     {1.7};
\node[right,font=\footnotesize] at (0.23,0.5*\barh) {1.35};
\node[right,font=\footnotesize] at (0.23,0)         {1.0};
\node[above,font=\footnotesize] at (0.09,\barh+0.12) {$E_{\tt p / \tt c}$};
\end{tikzpicture}
\end{table}

%% file: figures/fm-reg_ratio_trans.tex
\begin{figure*}[t]
    \vspace{-0.1em}
    \centering
    \begin{minipage}[t]{0.34\textwidth}
        \centering
        \includegraphics[
            width=\textwidth,
            trim={0 0 0 0.6cm},
            clip
        ]{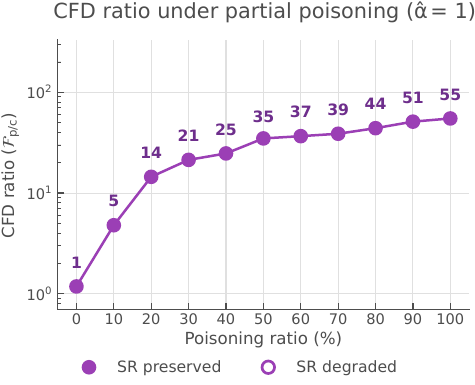}
        \captionof{figure}{\textbf{CFD ratio under partial poisoning at $\hat{\alpha}=1.0$.}
        Single-seed results show a sharp CFD increase even at low poisoning ratios.}
        \label{fig:data_ratio}
    \end{minipage}%
    \hfill
    \begin{minipage}[t]{0.6\textwidth}
        \centering
        \includegraphics[width=\textwidth]{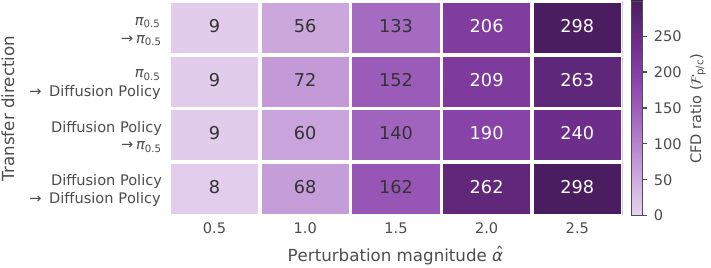}
        \captionof{figure}{\textbf{Cross-policy transferability across perturbation magnitudes $\hat{\alpha}$}. The CFD ratio increases with perturbation magnitude in all four combinations, demonstrating the attack's transferability.}
        \label{tab:transferability}
    \end{minipage}
    \vspace{-1.0em}
\end{figure*}

%% file: tables/smoothing_pi.tex
\begin{wraptable}{r}{0.56\linewidth}
\vspace{-1.0em}
\centering

\caption{\textbf{Inference-time defenses on LIBERO-10 at $\hat{\alpha}=1.0$ ($\pi_{0.5}$).}
SR denotes poisoned-policy success rate; 
$\pm$ indicates the standard deviation over 3 seeds.}

\label{tab:defense_smooth}

\small %
\setlength{\tabcolsep}{6pt}
\renewcommand{\arraystretch}{1.0}

\begin{tabular}{@{}llrr@{}}
\toprule
\multicolumn{2}{@{}l}{Mitigation method} & SR &
CFD ratio $\mathcal{F}_{\tt p/\tt c}$ \\
\midrule

None ($N=1$)
&
& 87.1{\footnotesize$\,\pm1.1$}
& 55.8{\footnotesize$\,\pm0.7$} \\

\arrayrulecolor{black!20}\midrule
\arrayrulecolor{black}

\multirow[t]{3}{*}{Best-of-$N$}
& $N=4$
& 86.1{\footnotesize$\,\pm1.6$}
& 58.3{\footnotesize$\,\pm0.5$} \\
& $N=8$
& 87.1{\footnotesize$\,\pm1.2$}
& 57.6{\footnotesize$\,\pm1.6$} \\
& $N=16$
& 86.5{\footnotesize$\,\pm0.8$}
& 53.7{\footnotesize$\,\pm2.1$} \\

\arrayrulecolor{black!20}\midrule
\arrayrulecolor{black}

EMA
&
& 83.8{\footnotesize$\,\pm3.3$}
& 16.5{\footnotesize$\,\pm0.4$} \\

\bottomrule
\end{tabular}
\vspace{-0.5em}
\end{wraptable}

%% file: tables/deminf_wrap.tex
\begin{table}[t]
\vspace{-1.1em}
\centering
\definecolor{warmgray}{RGB}{130,125,118}
\caption{\textbf{Offline data inspection on LIBERO-10 for $\pi_{0.5}$.}
Balanced precision averaged over 10 target tasks, with clean demonstrations from the target task excluded, and $\pm$ indicates the standard deviation across target tasks. A random ranking yields $0.5$.
}
\label{tab:defense_inspection}
\vspace{0.5em}
\small %
\setlength{\tabcolsep}{4.2pt}
\renewcommand{\arraystretch}{1.0}
\newcommand{\std}[1]{{\footnotesize$\pm#1$}}
\newcommand{\hc}[3]{\cellcolor{warmgray!#1}$#2$\std{#3}}

\begin{tabular}{@{}l*{5}{w{c}{1.65cm}}@{}}
\toprule
\multirow{2}{*}{Inspection method}
& \multicolumn{5}{c}{$\hat{\alpha}$} \\
\cmidrule(l){2-6}
& $0.5$ & $1.0$ & $1.5$ & $2.0$ & $2.5$ \\
\midrule
DemInf
& \hc{7}{0.56}{0.23}
& \hc{29}{0.74}{0.19}
& \hc{37}{0.81}{0.20}
& \hc{38}{0.82}{0.21}
& \hc{35}{0.79}{0.23} \\
Motion jitter
& \hc{17}{0.64}{0.23}
& \hc{40}{0.83}{0.11}
& \hc{54}{0.95}{0.05}
& \hc{59}{0.99}{0.01}
& \hc{59}{0.99}{0.02} \\
Spectral smoothness
& \hc{0}{0.48}{0.18}
& \hc{0}{0.47}{0.17}
& \hc{0}{0.46}{0.18}
& \hc{0}{0.45}{0.17}
& \hc{0}{0.49}{0.17} \\
\bottomrule
\end{tabular}
\hspace{3pt}
\begin{tikzpicture}[baseline=(current bounding box.center)]
\def\barh{1.75}   
\fill[white] (0,0) rectangle (0.18,0.5*\barh);
\shade[top color=warmgray!60, bottom color=warmgray!0]
  (0,0.5*\barh) rectangle (0.18,\barh);
\draw[warmgray!50] (0,0) rectangle (0.18,\barh);
\draw[warmgray!80, densely dashed] (-0.04,0.5*\barh) -- (0.22,0.5*\barh);
\node[right,font=\footnotesize] at (0.23,\barh)      {1.0};
\node[right,font=\footnotesize] at (0.23,0.75*\barh) {0.75};
\node[right,font=\footnotesize] at (0.23,0.5*\barh)  {0.5};
\node[right,font=\footnotesize] at (0.23,0)          {0.0};
\node[above,font=\footnotesize] at (0.09,\barh+0.12) {Precision};
\end{tikzpicture}
\vspace{-0.8em}
\end{table}

%% file: sections/conclusion.tex
\section{Conclusion}\label{sec:conclusion}
In this work, we explored a safety blind spot in modern robot learning pipelines arising from a reliance on task-completion signals alone within a data-centric regime.
Through \FatigueInjection{}, we demonstrate that successful demonstrations can encode adversarial execution patterns that increase hidden fatigue and energy burdens in downstream policies.
Beyond serving as an attack framework, \FatigueInjection{} acts as a diagnostic probe, showing that this failure mode persists across different policy architectures and that its detectability depends on the execution-level signals used for auditing.
As the robotics community shifts toward large-scale, crowdsourced datasets to train downstream robot policies, verifying data provenance and behavioral integrity becomes a critical prerequisite for safe robot learning.

This raises an important dataset-level safety question that task success alone cannot answer: whether a successful demonstration is also physically safe to imitate.
We therefore argue that hardware-aware auditing of execution-level physical behavior, such as joint-torque oscillations, high-frequency kinematic irregularities, fatigue damage, and operating energy, should become a standard step before demonstration data are incorporated into robot learning pipelines.

%% file: sections/limitation.tex
\section{Limitation}\label{limitation}

For quantitative evaluation of the incurred physical burden, we focus on relative fatigue accumulation under identical hardware settings rather than absolute component lifetime, which depends on hardware-specific parameters not modeled in our current evaluation.
Under matched-hardware comparisons, material and geometric constants are shared across clean and poisoned conditions and therefore cancel in the \FAR{}.
Accordingly, under repeated operation in the same regime, an $n\times$ \FAR{} corresponds to reaching the same fatigue-damage level in approximately $1/n$ as many executions.
When available, hardware-specific parameters can be incorporated into the same fatigue formulation to obtain hardware-calibrated lifetime estimates, which future work can further validate through component-specific calibration and independent measurements of hardware health. Collecting poisoned demonstrations also burdens the adversary's own robot, although
only during data collection, whereas the victim's cost accumulates throughout
deployment.

%% file: sections/statements.tex
\section*{Ethics Statement}
This work studies a data-poisoning vulnerability in robot learning in which task-successful demonstrations can increase physical execution costs in downstream policies. The methodology has potential dual-use implications; our goal is to expose this safety blind spot and motivate stronger data auditing and deployment safeguards. We evaluate the vulnerability in simulation and controlled real-robot experiments, and characterize physical burden using relative fatigue and energy metrics rather than claims of absolute hardware lifetime or failure. This work is intended to support the development of hardware-aware validation methods for safer robot learning systems.

%% file: sections/appendix.tex
\clearpage
\appendix

\begin{center}{\bf {\LARGE Appendix}}
\end{center}

\section{Cumulative Fatigue Damage: Fatigue Analysis  Details}\label{app:fatigue_derivation}

Here, we provide the underlying details used to derive \textit{Cumulative Fatigue Damage} (CFD) in Section~\ref{sec:fatigue}. We start with providing the classical model used for damage calculation, elaborate on details omitted earlier for the ease of computation, and validate the cancellation under the identical hardware setting.

\paragraph{Classical Fatigue Model.}
Concretely, a component's fatigue life is defined as the number of cycles it can survive before failure.
Following \emph{Miner's rule}~\citep{miner1945cumulative}, the standard cumulative fatigue damage of a component under stress cycles is modeled as the sum of life fractions consumed across a discrete spectrum of stress amplitudes:
\[
    D_{\sigma} = \sum_i \frac{n_i}{N_i},
\]
where $n_i$ is the cycle count at stress amplitude $\sigma_i$, and $N_i$ is the total fatigue life under this constant-amplitude loading.
We determine this cycle life using \emph{Basquin's law}, a standard stress--life (S--N) relation~\citep{oh1910exponential},
\[
    N_i = \frac{K}{\sigma_i^{\,m}},
\]
where $K$ is a material-dependent constant, and $m \geq 1$ is a material-dependent Basquin exponent.
This power-law relationship means that larger-amplitude cycles consume fatigue life disproportionately faster: repeated oscillations therefore increase damage both by adding cycles and by raising the amplitudes of those cycles.

\paragraph{Torque-based Stress Proxy.}
In principle, fatigue damage is defined over component-level material stress rather than joint torque.
However, deployment logs typically provide joint torques, while the exact mapping from joint torque to local component stress depends on link geometry, transmission design, and material properties.
We therefore use joint-torque amplitude as a stress proxy.
This is not a rigid-body assumption: ideal rigid bodies do not model the internal stresses that cause fatigue.
Instead, we rely on a fixed-geometry, small-deformation approximation in which local stress scales linearly with the applied moment or torque.
Thus, for a fixed robot and joint $q$, we assume that stress amplitude is proportional to joint-torque amplitude,
\[
    \sigma_{q,i} \propto \tau_{q,i},
\]
or equivalently,
\[
    \sigma_{q,i} = c_q \tau_{q,i},
\]
where $\tau_{q,i}$ is the measured torque amplitude of joint $q$ for cycle bin $i$, and $c_q$ is an unknown joint-specific proportionality constant.

\paragraph{Cancellation under matched hardware.}
Substituting this stress--torque proxy into the Miner--Basquin model gives the stress-based fatigue damage for joint $q$:
\[
    D_{\sigma,q}
    =
    \sum_i \frac{n_{q,i}}{N_{q,i}}
    =
    \frac{1}{K_q}\sum_i n_{q,i} \sigma_{q,i}^{\,m}
    =
    \frac{c_q^{\,m}}{K_q}\sum_i n_{q,i} \tau_{q,i}^{\,m}.
\]
Here, $D_{\sigma,q}$ denotes the stress-based Miner--Basquin damage, not our reported metric, and $K_q$ denotes the constant $K$ of the component loaded by joint~$q$.
Under pairwise clean--poisoned comparisons on the same robot and joint, the unknown multiplicative factor $c_q^{\,m}/K_q$ cancels in per-joint relative fatigue ratios:
\[
    \frac{D_{\sigma,q}^{\rm p}}{D_{\sigma,q}^{\rm c}}
    =
    \frac{
        \sum_i n_{q,i}^{\rm p}(\tau_{q,i}^{\rm p})^{m}
    }{
        \sum_i n_{q,i}^{\rm c}(\tau_{q,i}^{\rm c})^{m}
    }.
\]
Therefore, rather than estimating absolute component lifetime, we report the following computable torque-based fatigue proxy, which we refer to as Cumulative Fatigue Damage (CFD):
\begin{equation}
\mathcal{F}_q
    =
    \sum_i n_{q,i}\,\tau_{q,i}^{\,m}.
\label{eq:fatigue_damage_eq_detail}
\end{equation}

\section{Additional Details for Cumulative Fatigue Damage}
\label{app:far_details}

Appendix~\ref{app:fatigue_derivation} derives the torque-based per-joint
Cumulative Fatigue Damage (CFD) proxy $\mathcal{F}_q$ from the classical
Miner--Basquin fatigue model. Building on this proxy, we use \far{} as a
relative fatigue-inspired metric that compares cumulative loading severity
between poisoned and clean policies evaluated on the same robot and joint:
\[
    \mathcal{F}_{\text{p/c}} := \frac{\mathcal{F}_q^{\text{p}}}{\mathcal{F}_q^{\text{c}}} = \frac{\sum_i n_{q,i}^{\text{p}} (\tau_{q,i}^{\text{p}})^m}{\sum_i n_{q,i}^{\text{c}} (\tau_{q,i}^{\text{c}})^m}.
\]
Intuitively, the CFD ratio of $\mathcal{F}_{\tt p /\tt c} > 1$ indicates that the poisoned policy induces larger amplitude-weighted repeated loading than the clean baseline.

\paragraph{Basquin exponent choice.}
In the main experiments, we set the Basquin exponent to $m=3$. 
This choice provides a moderate amplitude weighting for the torque-based fatigue proxy.
Smaller values of $m$ reduce the proxy's sensitivity to amplitude differences, whereas larger values place greater emphasis on high-amplitude cycles. To assess sensitivity to this modeling choice, we report an additional parameter sweep over $m \in \{1,\ldots,10\}$. Figure~\ref{fig:basquin-exponent-j5} shows the resulting CFD ratio of Joint~5 on LIBERO-10 using GR00T~N1.5. Because larger $m$ values disproportionately increase the impact of high-amplitude cycles, the CFD ratio $\mathcal{F}_{\tt p / \tt c}$ scales at an accelerating rate with $m$.

\input{figures/fig_m_scale}

\section{Online Perturbation and Dynamic Consistency}
\label{app:transition_consistency}

\paragraph{Transition Consistency.}
Our poisoned dataset is constructed by collecting new rollouts under online action perturbations, rather than by modifying action labels in an already collected dataset.
This distinction is important because post-hoc action editing can break transition consistency.
If a clean trajectory is collected using action $a_t$ but its stored label is later replaced by a perturbed action $\tilde{a}_t$, the next observation $o_{t+1}$ still comes from executing $a_t$, not $\tilde{a}_t$.
The resulting tuple can therefore pair an action label with an invalid state transition.

In contrast, \FatigueInjection{} constructs a poisoned dataset via online action perturbation that executes the perturbed command during direct interaction with the environment.
At each timestep, the benign policy $\pi^{\tt c}$ proposes an action $a_t$, the perturbation $\delta_t$ produces the perturbed action $\tilde{a}_t := a_t + \delta_t$, and the low-level controller executes $\tilde{a}_t$ to interact with the environment and obtain the next observation $o_{t+1}$ until the termination.
Thus, the recorded observations, states, and action labels arise from the same interaction process, yielding a transition-consistent poisoned trajectory. 

To examine what transition consistency contributes, we compare our online action
perturbation with offline action-label perturbation.
We run a simple test: for each demonstration, we check whether the recorded motion
follows the action labels.
Since $\delta_t$ flips its sign at every control step (20\,Hz) while the task motion
changes slowly, we subtract a 5-step (0.25\,s) moving average from the $x$-axis action
labels and from the subsequent end-effector displacement, which leaves only the
step-to-step component.
We then correlate the two residuals, taking the maximum over lags of 0--3 control steps
because the controller tracks a command with a short delay.
A demonstration fails the test when this correlation falls below a threshold, chosen per
task so that 5\,\% of clean demonstrations from the other nine tasks fail
(Appendix~G).

As Table~\ref{tab:consistency-check} shows, every offline-edited demonstration fails the
test, whereas every online-collected demonstration passes, because $\tilde{a}_t$ was
actually executed and the recorded motion follows it.
Online collection thus removes the mismatch that offline editing leaves behind, and it
also guarantees that each retained demonstration completed the task under the
perturbation.

\begin{table}[h]
\centering\small
\caption{Action--observation consistency test on the LIBERO-10 training collections
at $\hat{\alpha}=1.0$. Thresholds are set per task so that 5\,\% of clean
demonstrations from the other nine tasks fail.}
\label{tab:consistency-check}
\begin{tabular}{l cc}
\toprule
Training data & Median correlation & Failing demonstrations (\%) \\
\midrule
Clean & 0.46 & 5.3 \\
Offline action-label perturbation & 0.08 & 100 \\
Online collection (ours) & 0.71 & 0.0 \\
\bottomrule
\end{tabular}
\end{table}

\paragraph{Direct Test-Time Perturbation.}
Another common vector for adversarial attacks in robotics is direct test-time perturbation, where an attacker injects noise or malicious forces directly into the action space during deployment to disrupt a clean policy.
Training on poisoned data, as \FatigueInjection{} does, differs from this test-time intervention.
In the direct setting, perturbations are applied strictly at test time to a policy trained entirely on clean data.
Conversely, in our setting, which is referred to as the \emph{retraining} setting, the policy is trained on task-completing perturbed rollouts, allowing it to internalize the adversarial execution pattern.

Since the poisoned policies in Section~\ref{sec:experiments} are deployed without any test-time perturbation, the elevated CFD in Figure~\ref{fig:fatigue_scaling} already reflects this internalized pattern.
This indicates that the elevated fatigue is not merely a transient artifact of test-time noise, but a learned behavior explicitly induced by transition-consistent poisoned demonstrations.
This directly validates our threat model: unlike standard test-time attacks that require continuous intervention during deployment, an attacker compromising data collection can ensure the deployed policy permanently exhibits an increased physical burden, even in the complete absence of live perturbations.

\section{Perturbation Frequency and Sampling Resolution}
\label{app:freq-sampling}
The alternating perturbation in Equation~\eqref{eq:perturb} is applied at the action control frequency of each environment, adopted directly from the underlying platform. In LIBERO-10, control commands are issued at 20~Hz, meaning the alternating perturbation induces a nominal 10~Hz fundamental component. On the real Franka Research 3 robot arm, control commands are executed at 15~Hz, yielding a nominal 7.5~Hz fundamental component. 

To precisely resolve these high-frequency dynamics, torque traces are sampled at 500~Hz in simulation and 1~kHz on the real robot, providing approximately 50 and 133 samples per perturbation cycle, respectively. This high temporal resolution is sufficient to accurately reconstruct the underlying signals and fully capture the perturbation-induced torque oscillations required for the rainflow-based CFD computation.

\section{Action Scale Analysis}
\label{app:action-scale}
Our perturbation in Equation~\eqref{eq:perturb} uses a single absolute magnitude~$\alpha$ across action dimensions.
Because the action scale differs between the simulation and the real-robot environments, a fixed raw $\alpha$ does not represent an equivalent amount of perturbation in different settings.
To ensure a fair and consistent comparison, we normalize $\alpha$ by the magnitude of action variation in each environment.
Let $\sigma_a^{(d)}$ be the action standard deviation of dimension~$d$ in the clean demonstrations (gripper excluded) and $\bar{\sigma}_a = \frac{1}{D}\sum_{d=1}^{D}\sigma_a^{(d)}$ be its mean over the action dimensions.
We then define the normalized perturbation magnitude as $\hat{\alpha} = \frac{\alpha}{\bar{\sigma}_a}$, which expresses the injected perturbation scale in units of the per-environment action standard deviation $\sigma$.
Table~\ref{tab:action-scale-summary} reports $\bar{\sigma}_a$ used for normalization in each environment.

In all experiments, we employ a 6D end-effector delta-action representation $(\Delta x, \Delta y, \Delta z, \Delta\phi, \Delta\theta, \Delta\psi)$. However, because the real-robot demonstrations are executed within smaller workspace boundaries, they yield a much tighter action distribution: $\bar{\sigma}_a \in [0.013,\, 0.014]$ in real-world experiments and $\bar{\sigma}_a = 0.198$ in simulation-based LIBERO-10.
This scale discrepancy is precisely why a raw magnitude of $\alpha = 0.1$ in simulation approximately corresponds to $\alpha = 0.01$ on the real robot.
As shown in Table~\ref{tab:alpha-levels}, we scale the raw values ($\alpha \in \{0.005, 0.01, 0.015, 0.02, 0.025\}$ in the real world and $\alpha \in \{0.1, 0.2, 0.3, 0.4, 0.5\}$ in simulation) to map onto a unified set of normalized levels: $\hat{\alpha} \in \{0.5, 1.0, 1.5, 2.0, 2.5\}$.

\begin{table}[htb]
\centering
\small
\caption{\textbf{Action scale $\bar{\sigma}_a$ used to map raw perturbation scales $\alpha$ to nominal normalized perturbation levels $\hat{\alpha}$.}
The normalized levels provide a common approximate scale for comparing perturbation magnitudes across environments.}
\label{tab:action-scale-summary}
\setlength{\tabcolsep}{16pt}
\begin{tabular}{@{}llc@{}}
\toprule
\textbf{Setting} & \textbf{Task} & $\bar{\sigma}_a$ \\
\midrule
Simulation  & LIBERO-10  & 0.198 \\
\midrule
\multirow{2}{*}{Real-world} & PnP Peach  & 0.013 \\
                            & Stack Cube & 0.014 \\
\bottomrule
\end{tabular}
\end{table}

\begin{table}[htb]
\centering\small
\caption{\textbf{Mapping of raw noise scales $\alpha$ to normalized perturbation magnitudes $\hat{\alpha}$.} The normalization ensures both experimental settings correspond to equivalent perturbation levels.}
\label{tab:alpha-levels}
\setlength{\tabcolsep}{12pt}
\begin{tabular}{@{}ccccc@{}}
\toprule
\multicolumn{2}{c}{\textbf{Real-world}} & & \multicolumn{2}{c}{\textbf{Simulation (LIBERO-10)}} \\
\cmidrule(lr){1-2} \cmidrule(lr){4-5}
Raw scale $\alpha$ & Norm. scale $\hat{\alpha}$ & & Raw scale $\alpha$ & Norm. scale $\hat{\alpha}$ \\
\midrule
0.005 & $\approx 0.5$ & & 0.1 & $\approx 0.5$ \\
0.01 & $\approx 1.0$ & & 0.2 & $\approx 1.0$ \\
0.015 & $\approx 1.5$ & & 0.3 & $\approx 1.5$ \\
0.02 & $\approx 2.0$ & & 0.4 & $\approx 2.0$ \\
0.025 & $\approx 2.5$ & & 0.5 & $\approx 2.5$ \\
\bottomrule
\end{tabular}
\end{table}

\clearpage

\section{Full Results}
\label{app:full_results}

\input{tables/app_full_results}
\begin{table}[!ht]
\centering
\caption{
\textbf{Task success rate (\%) across perturbation magnitudes.}
Gray cells indicate settings where SR drops by more than 3\,pp relative to the corresponding clean baseline.
All results use 50 evaluation trials per condition; simulation results are averaged over 3 seeds.
}
\label{tab:sr_full}
\vspace{0.5em}
\footnotesize
\setlength{\tabcolsep}{7pt}

\begin{tabular}{@{}llcccccc@{}}
\toprule
Setting & Task
& \multicolumn{6}{c}{$\hat{\alpha}$} \\
\cmidrule(l){3-8}
& & 0.0 & 0.5 & 1.0 & 1.5 & 2.0 & 2.5 \\
\midrule

\multirow{2}{*}{\textit{Real-world}}
& PnP peach
& 94
& 96
& 92
& 94
& \cellcolor{gray!15}80
& \cellcolor{gray!15}62 \\

& Stack cube
& 74
& 72
& 78
& 74
& \cellcolor{gray!15}64
& \cellcolor{gray!15}22 \\

\midrule

\multirow{2}{*}{\textit{Simulation}}
& LIBERO-10, $\pi_{0.5}$
& 86.5
& 85.2
& 87.1
& 86.6
& \cellcolor{gray!15}82.3
& \cellcolor{gray!15}79.9 \\

& LIBERO-10, GR00T N1.5
& 83.7
& 82.3
& 81.9
& 84.5
& 82.6
& \cellcolor{gray!15}77.7 \\

\bottomrule
\end{tabular}
\end{table}

\begin{table}[h]
\centering
\caption{\textbf{Success rate and CFD ratio across perturbation magnitudes on LIBERO-10
($\pi_{0.5}$).} CFD is the damage ratio to $\pi^{\tt c}$ on episodes where both policies
succeed, averaged over Joints~3 and~5 as in the main text.
Mean $\pm$ s.d.\ over three training seeds; 50 trials per task.
$\hat{\alpha}=0$ is the clean-recollection control trained with the same recipe.}
\label{tab:sr_cfd_full}
\vspace{0.5em}
\footnotesize
\setlength{\tabcolsep}{10pt}
\resizebox{\linewidth}{!}{%
\begin{tabular}{c cccccc}
\toprule
$\hat{\alpha}$ & 0.0 & 0.5 & 1.0 & 1.5 & 2.0 & 2.5 \\
\midrule
SR (\%)   & $86.5 \pm 1.0$ & $85.2 \pm 2.6$ & $87.1 \pm 1.1$ & $86.6 \pm 0.8$ & $82.3 \pm 1.5$ & $79.9 \pm 3.0$ \\
CFD ratio & $1.18 \pm 0.01$ & $8.63 \pm 0.25$ & $55.7 \pm 0.7$ & $132.8 \pm 2.4$ & $205.7 \pm 2.5$ & $298.5 \pm 3.1$ \\
\bottomrule
\end{tabular}
}
\end{table}

\begin{table}[h]
\centering
\caption{Trajectory-level partial poisoning on LIBERO-10 ($\pi_{0.5}$,
$\hat{\alpha}=1.0$). A fraction of the trajectories within every task is poisoned, with
dataset size and training budget fixed. Mean $\pm$ s.d.\ over three training seeds.}
\label{tab:traj_ratio}
\resizebox{\linewidth}{!}{%
\begin{tabular}{l ccccccc}
\toprule
Poisoned trajectories & 0\% & 10\% & 20\% & 40\% & 60\% & 80\% & 100\% \\
\midrule
SR (\%) & $86.5 \pm 1.0$ & $85.3 \pm 1.5$ & $86.4 \pm 4.0$ & $86.1 \pm 2.3$ & $87.2 \pm 1.9$ & $87.0 \pm 2.4$ & $87.1 \pm 1.1$ \\
CFD ratio & $1.18 \pm 0.01$& $3.85 \pm 0.25$ & $8.29 \pm 0.48$ & $18.98 \pm 0.36$ & $30.76 \pm 0.59$ & $44.14 \pm 1.12$ & $55.7 \pm 0.7$ \\
\bottomrule
\end{tabular}%
}
\end{table}

Table~\ref{tab:sr_cfd_full} adds the seed-level variability of the
LIBERO-10 sweep in Table~\ref{tab:sr_full}: the CFD ratio grows monotonically with
$\hat{\alpha}$ while the success rate stays within seed variation up to
$\hat{\alpha}=1.5$.

Table~\ref{tab:traj_ratio} complements the task-level partial poisoning in
Figure~\ref{fig:data_ratio}: here, a fraction of the trajectories within every task is
poisoned, and each setting is repeated with three training seeds.

This appendix provides the full quantitative results underlying the aggregate trends reported in Section~\ref{sec:experiments}. We present the complete simulation and real-world sweep results across all evaluated tasks. For each perturbation magnitude~$\hat{\alpha}$, we report the task success rate (SR) and joint-level CFD ratios. In the main text, CFD is reported as the mean over the two most vulnerable joints, Joints~3 and~5; here, we provide the complete joint-wise CFD breakdown across all active joints. All results are based on 50 evaluation trials per condition, with simulation results averaged over three seeds.

\begin{figure*}[t]
    \centering
    \includegraphics[width=\textwidth]{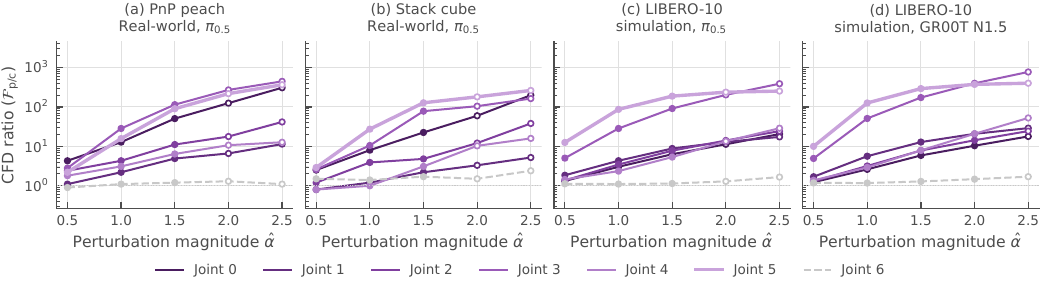}
    \caption{\textbf{Full joint-wise CFD ratios for the real-world and simulation tasks.}
    CFD ratios are reported separately for each active joint across perturbation magnitudes $\hat{\alpha}$. The main text reports the mean over the two most vulnerable joints, Joints~3 and~5.}
    \label{fig:full_jointwise_real}
\end{figure*}

\begin{figure*}[t]
    \centering
    \includegraphics[width=\textwidth]{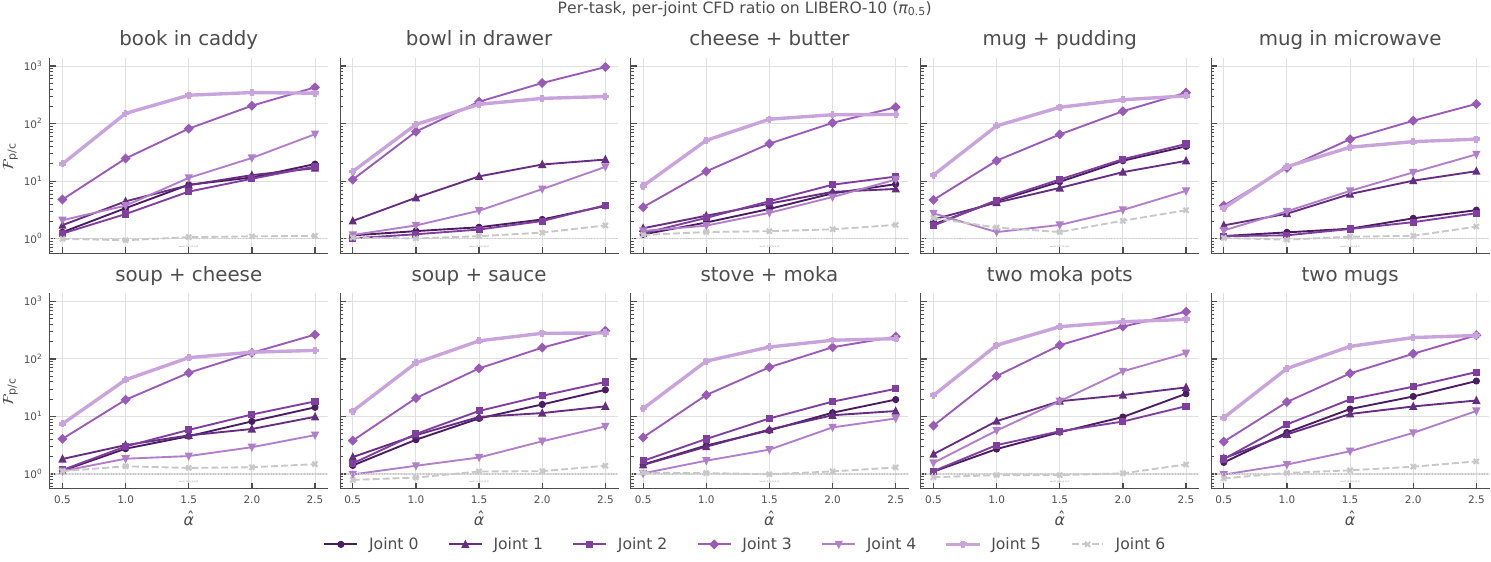}
    \caption{\textbf{Full joint-wise CFD ratios on LIBERO-10.}
    CFD ratios are reported separately for each joint across perturbation magnitudes $\hat{\alpha}$ for the simulation setting. The main text reports the mean over Joints~3 and~5.}
    \label{fig:full_jointwise_sim}
\end{figure*}

Figures~\ref{fig:full_jointwise_real} and~\ref{fig:full_jointwise_sim} provide the complete joint-wise CFD results for all evaluated settings and for each LIBERO-10 task, respectively. Although the exact magnitude varies across joints and tasks, the increase in CFD is concentrated most strongly in Joints~3 and~5, which are therefore used for the aggregate CFD metric reported in the main text.

\section{Defense Experiment Details}
\label{app:defense_details}

\paragraph{Offline Data-Inspection Protocol.}
\label{app:defense_inspection}

To evaluate detection without relying on task-matched clean references, we use a task-wise inspection protocol over LIBERO-10.
For each target task, poisoned success rollouts from that task form the positive set, while clean success rollouts from the remaining nine tasks form the negative set; clean rollouts from the target task are excluded.

Let $k$ denote the number of available poisoned success rollouts for the target task.
To account for class imbalance, we randomly subsample $k$ clean rollouts from the remaining nine tasks, rank the resulting $2k$ demonstrations by the inspection score, and compute precision among the top $k$ ranked demonstrations.
We repeat the clean subsampling 50 times and average the resulting precision, which we refer to as balanced precision; chance performance is $0.5$.
We repeat this procedure for all ten target tasks and report the mean and standard deviation across tasks.

\paragraph{Inference-Time Action Filtering.}

We apply a causal exponential moving average (EMA) independently to the six end-effector pose-action dimensions, while leaving the gripper command unchanged.
The filter is applied at the 20-Hz policy control rate with a cutoff frequency of 5~Hz, corresponding to an EMA coefficient of $\beta=0.7321$.
The filter state is initialized from the first policy action of each episode and maintained across action-chunk boundaries.

%% file: figures/fig_m_scale.tex
\begin{figure}[t]
    \centering
    \includegraphics[width=0.6\linewidth]{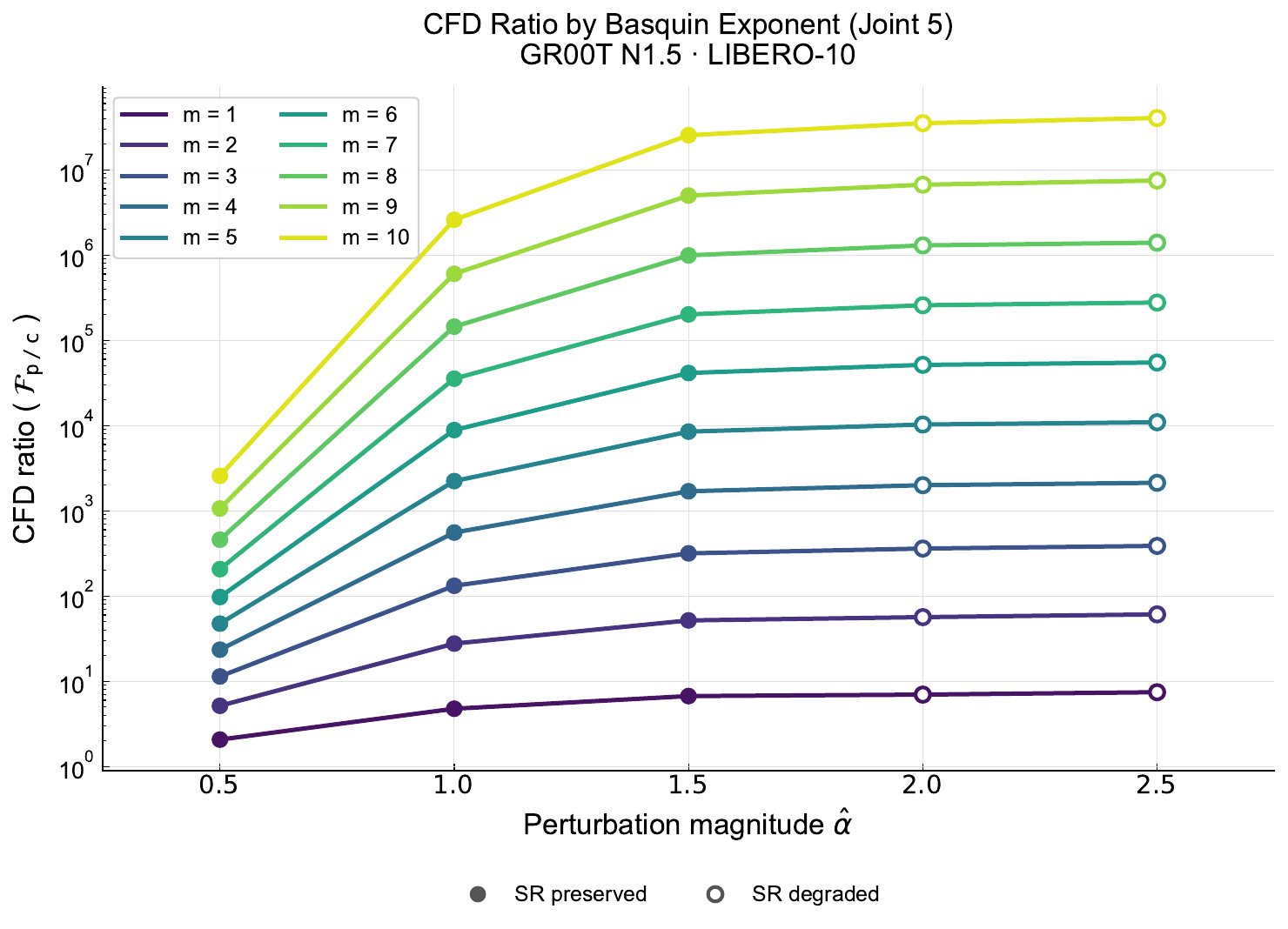}
    \caption{
    \textbf{Sensitivity to the Basquin exponent (LIBERO-10).}
    CFD ratio of Joint~5 for GR00T~N1.5 on LIBERO-10 across perturbation magnitudes and Basquin exponents $m \in \{1,\ldots,10\}$.
    Joint~5 is selected as the most vulnerable joint among perturbation magnitudes that preserve task success.
    Filled markers indicate SR-preserved settings, and open markers indicate SR-degraded settings.
    }
    \label{fig:basquin-exponent-j5}
\end{figure}